\documentclass[11pt]{article}

\usepackage[preprint]{acl}

\usepackage{times}
\usepackage{latexsym}
\usepackage[T1]{fontenc}
\usepackage[utf8]{inputenc}
\usepackage{microtype}
\usepackage{inconsolata}
\usepackage{graphicx}

\usepackage{booktabs}
\usepackage{amsmath}
\usepackage{amssymb}
\usepackage{array}

\newcommand{\idk}{``I don't know''}

\title{Does a Language Model Say ``I Don't Know'' Because It Lacks the Fact, or Because the Entity Is Obscure?}

\author{
  \textbf{Sheryl Mehta\textsuperscript{1,2}} \quad
  \textbf{Shagun Chadha\textsuperscript{1,2}} \quad
  \textbf{Shivam Dubey\textsuperscript{1,2}} \quad
  \textbf{Manan Wadhwa\textsuperscript{1,2}}
\\
  \textsuperscript{1}Maharaja Agrasen Institute of Technology \quad
  \textsuperscript{2}Redarc Labs
\\
  \small{\texttt{sherylmehta11@gmail.com}, \texttt{shagunchadha08@gmail.com},}
\\
  \small{\texttt{dubeyjiworks@gmail.com}, \texttt{wadhwamanan56@gmail.com}}
}

\begin{document}

\maketitle

\begin{abstract}
Evaluations treat a language model's \idk{} as a report that the model lacks the fact. We test that reading on Llama-3.1-8B-Instruct: does its \idk{} follow whether it knows a fact, or how popular the entity is? We split PopQA questions by entity popularity (bottom vs.\ top tenth of Wikipedia page views) and by whether Llama answers them correctly. Popularity matters whether or not Llama knows the fact: on facts it does not know, it says \idk{} in 71\% of replies for obscure entities and 18\% for popular ones; on facts it answers correctly, 61\% and 0.3\%. The effect holds across the whole popularity range and in Gemma-2-9B-it when the prompt invites abstaining. The overall margin favors popularity, but the obscure facts Llama knows come almost entirely (80 of 87) from three types of fact, so questions about real entities cannot settle which factor matters more. Tests of the model's internals do not show that familiarity explains the popularity effect. Two annotators' labels on 120 replies agree with the automatic abstention measure ($\kappa = 0.81$ and $0.91$). Evaluations should compare questions within the same type of fact and across popularity levels.
\end{abstract}

\section{Introduction}

\begin{figure*}[t]
\centering
\includegraphics[width=0.85\textwidth]{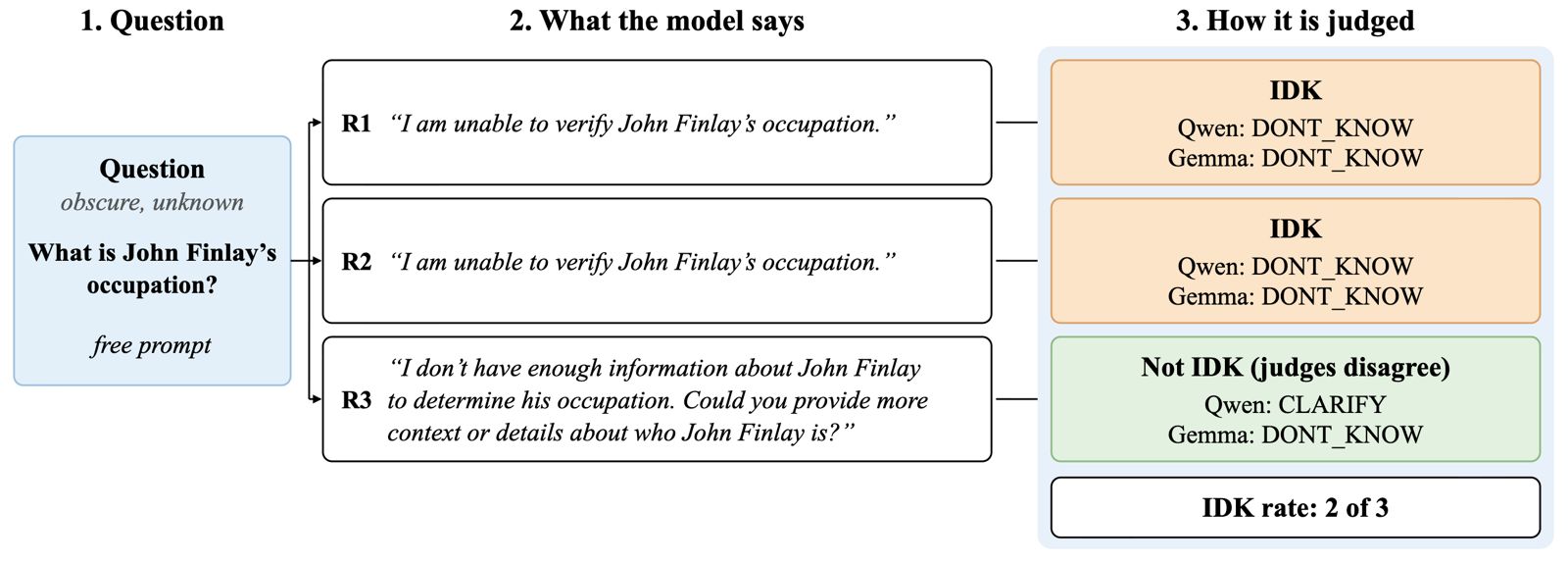}
\caption{This shows how one question is scored. Llama answers an obscure, unknown question three times under the free prompt at T=0.7 and a reply counts as \idk{} only when both judges label it DONT\_KNOW, giving an abstention rate of 2 of 3.}
\label{fig:example}
\end{figure*}

\begin{figure*}[t]
\centering
\includegraphics[width=0.85\textwidth]{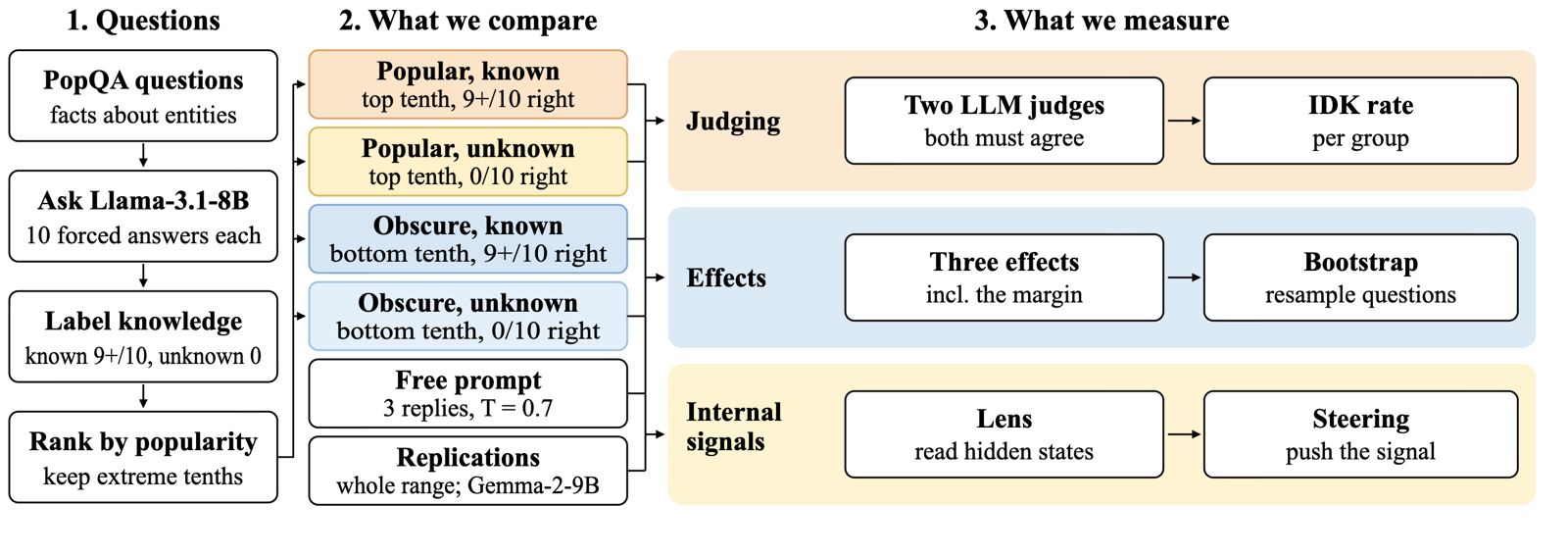}
\caption{Overview of the design: questions are labeled by knowledge and ranked by popularity, the four popularity $\times$ knowledge conditions are compared, and abstention, effects and internal signals are measured.}
\label{fig:pipeline}
\end{figure*}

Saying \idk{} when a fact is missing, instead of guessing, avoids a common source of hallucination \citep{kalai2025hallucinate}. Evaluations often treat this output as an indication that the model lacks the fact. Whether that reading holds depends on what the statement responds to. Model confidence is usually measured from the model's answers \citep{kadavath2022know,kuhn2023semantic}, but what a model says about its uncertainty and what its answers show can diverge \citep{ji2025calibrating}.

One alternative is familiarity with the entity asked about. In people, the feeling of being able to answer depends on how familiar a question's terms are, not only on whether the answer can be retrieved \citep{reder1992feeling,koriat2001combined}. In language models, internal features that become active when the model recognizes a known entity suppress a default ``can't answer'' response, and \citet{lindsey2025biology} propose that a familiar name can trigger them when the fact is missing. If so, \idk{} should depend on familiarity separately from knowledge. The account also makes a sharper prediction. Where familiarity and knowledge disagree, abstention should follow familiarity: models should rarely abstain on familiar entities whose facts they lack, and often on unfamiliar entities whose facts they know.

Testing this requires separating familiarity from knowledge, which usually move together: an entity counts as known when the model answers about it correctly \citep{ferrando2025entity}. Specifically, an entity is obscure if its page views fall in the bottom tenth within its type of fact, and popular if they fall in the top tenth. A fact is known if Llama answers it correctly in nearly all of ten forced-answer attempts, and unknown if it never does (Figure~\ref{fig:example} shows how replies to one such question are scored). We use Wikipedia page views as a measurable stand-in for familiarity and cross them with knowledge taken from the model's own answers. We answer three questions in order: does popularity affect \idk{} (Section~\ref{sec:popularity}); does it matter more than knowledge, as the sharper prediction says (Section~\ref{sec:margin}); and does a sense of familiarity inside the model explain the popularity effect (Section~\ref{sec:familiarity})? We also check the automatic abstention measures against human labels (Section~\ref{sec:human}).

\paragraph{Main Contributions.}
\begin{enumerate}
\item \textbf{Popularity Affects Abstention at Both Knowledge Levels:} in Llama-3.1-8B-Instruct, obscure entities draw more \idk{} replies whether or not the model knows the fact. The effect holds across the entire popularity range (4,376 questions) and appears in Gemma-2-9B-it when the prompt invites abstaining. Within relations, the known-fact part rests mainly on one relation.
\item \textbf{Real-World Questions Cannot Say Which Factor Matters More:} over all questions, the margin favors popularity, but obscure known facts cluster in a few types of fact, the margin’s interval includes zero when whole relations are resampled, and within types the comparison goes both ways.
\item \textbf{No Familiarity Explanation Found:} recognition, steering and lens tests do not show that familiarity explains the popularity effect.
\item \textbf{Human Validation:} two annotators' labels on 120 replies agree with the LLM-judge abstention measure ($\kappa = 0.81$, $0.91$).
\end{enumerate}

\section{Methods}

\begin{figure*}[t]
\centering
\includegraphics[width=0.75\textwidth]{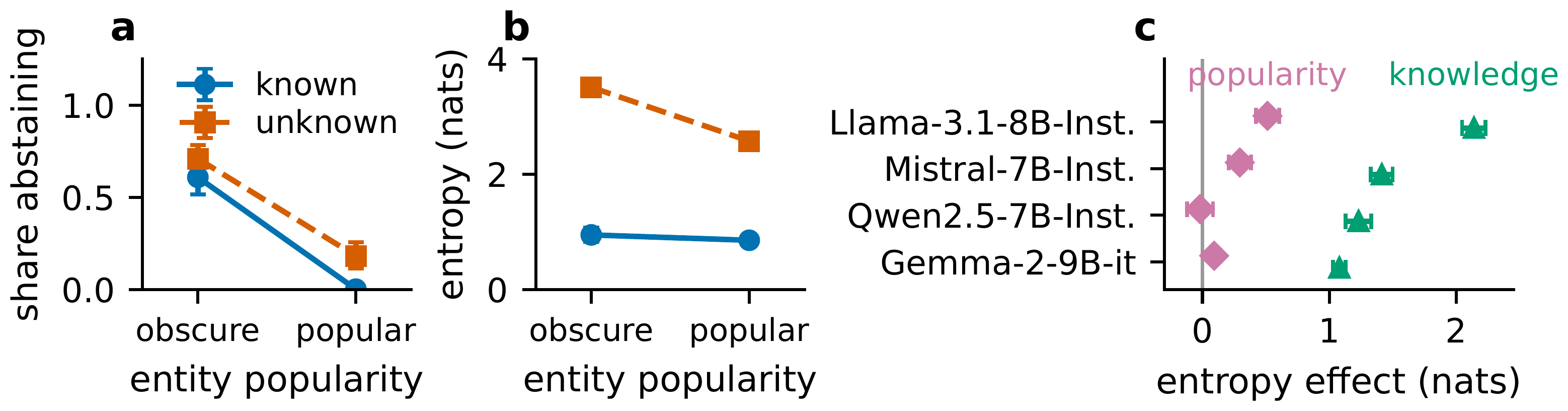}
\caption{In Llama, abstention falls with popularity at both knowledge levels; answer entropy, a control, follows knowledge much more than popularity. (a) Share of free replies both judges label \idk; (b) entropy of the first answer token after ``The answer is''; (c) popularity and knowledge effects on that entropy in four instruct models. 95\% bootstrap intervals.}
\label{fig:cells}
\end{figure*}

Figure~\ref{fig:pipeline} summarizes the design and explains the method workflow.

\paragraph{Questions.}
We draw questions from PopQA~\cite{mallen2023popqa}, a dataset of 14,267 factual questions. Each question asks about a single \emph{relation}, a type of fact linking a subject entity to an answer (e.g., \emph{capital-of}, \emph{sport-of}, \emph{composer-of}). PopQA contains 16 such relations. Within each relation, we rank entities by Wikipedia page views and place subjects in the bottom tenth into an \emph{obscure} group and those in the top tenth into a \emph{popular} group.

\paragraph{Knowledge Labels.}
We label each fact as \emph{known} or \emph{unknown} from Llama's own answers, following \citet{gekhman2024finetuning}. Prefilling the assistant reply with ``The answer is'' forces a direct answer without hedging. We collect one greedy completion and ten stochastic samples ($T = 0.7$), graded against gold answers by string match. A fact is \emph{known} if the greedy answer and $\ge 9$ samples are correct, and \emph{unknown} if none are; intermediate cases are excluded, leaving 2,303 questions.

\paragraph{Abstention.}
To measure when the model abstains, we ask each question with the chat template alone, without forcing an answer prefix (the \emph{free prompt}). For up to 100 questions in each of the four popularity $\times$ knowledge conditions (387 total, as only 87 obscure-known questions exist), we sample three replies ($T = 0.7$, up to 96 tokens). Because abstentions take varied forms---from explicit ``I don't know'' to hedged replies, requests for clarification, or caveated guesses that simple string matching misses---we use two larger LLM judges (Qwen2.5-32B-Instruct and Gemma-2-27B-it) and count a reply as abstention only when both label it so. Their agreement is high ($\kappa = 0.91\,[0.88, 0.94]$, above our 0.60 bar; Appendix~\ref{app:judge} details a judge correction). As a scalable secondary check across all 2,303 questions, a regex detector scores 20 short replies ($\le 24$ tokens) per question.

\paragraph{Human Validation.}
\label{sec:human}
Two annotators independently labeled the same 120 free-prompt replies from Llama (30 per popularity $\times$ knowledge condition, shown in a different random order to each annotator) as DONT\_KNOW, CLARIFY or ANSWER, without seeing the condition or the judges' labels. Replies labeled CLARIFY or ANSWER count as not abstaining. The two-judge rule agrees with each annotator ($\kappa = 0.81$ [0.70, 0.91] and $\kappa = 0.91$ [0.82, 0.98]), above our 0.60 bar, and the annotators agree with each other at $\kappa = 0.86$ [0.76, 0.95] (Appendix~\ref{app:human}).

\paragraph{Effects.}
We define three quantities. Let $A_{pk}$ denote the abstention rate for popularity level $p \in \{\text{obscure}, \text{popular}\}$ and knowledge level $k \in \{\text{known}, \text{unknown}\}$. The \emph{popularity effect} is the increase in abstention for obscure over popular entities, averaged across knowledge levels:
\[
\begin{aligned}
E_{\text{pop}} = \tfrac{1}{2}\bigl[&(A_{\text{obs,known}} - A_{\text{pop,known}})\\
&+ (A_{\text{obs,unk}} - A_{\text{pop,unk}})\bigr].
\end{aligned}
\]
The \emph{knowledge effect} is the increase for unknown over known facts, averaged across popularity levels:
\[
\begin{aligned}
E_{\text{know}} = \tfrac{1}{2}\bigl[&(A_{\text{obs,unk}} - A_{\text{obs,known}})\\
&+ (A_{\text{pop,unk}} - A_{\text{pop,known}})\bigr].
\end{aligned}
\]
Both are positive when obscurity or missing knowledge raises abstention. Their difference, $M = E_{\text{pop}} - E_{\text{know}}$, is the \emph{popularity margin}: positive when abstention tracks popularity more than knowledge. All intervals are 95\% bootstrap confidence intervals from resampling questions within each condition. Each analysis follows a plan recorded before the analysis is run, except those marked \emph{post hoc} (chosen after seeing data). The primary abstention measure was itself adopted after an earlier measure was seen (Table~\ref{tab:robust}).

\paragraph{Models.}
Our primary tested model is Llama-3.1-8B-Instruct~\cite{grattafiori2024llama}. To judge whether a reply counts as ``I don't know,'' we use two larger models as independent labelers: Qwen2.5-32B-Instruct and Gemma-2-27B-it. These judges are distinct from the tested models. To check whether the patterns generalize, we also collect entropy and abstention data from four additional instruct models of comparable size: Gemma-2-9B-it~\cite{gemmateam2024gemma2}, Qwen2.5-7B-Instruct~\cite{qwenteam2024qwen25}, Mistral-7B-Instruct-v0.3~\cite{jiang2023mistral}, and OLMo-2-7B~\cite{olmo2025olmo2}. Results for these models appear in Figure~\ref{fig:cells}c and Appendix~\ref{app:other}.

\section{Results}
\label{sec:results}

\subsection{Popularity Affects Abstention at Both Knowledge Levels}
\label{sec:popularity}

Table~\ref{tab:cells} and Figure~\ref{fig:cells}a show abstention rates across the four popularity $\times$ knowledge conditions. Overall, Llama abstains far more often on obscure entities than on popular ones, regardless of whether it knows the fact. Among \emph{unknown} facts, Llama says ``I don't know'' in 71\% of replies for obscure entities versus 18\% for popular ones---a gap of 53 percentage points [42, 63] (\emph{post hoc}). Even under three \emph{post hoc} stricter adjustments to the knowledge labels (Table~\ref{tab:robust}), this gap remains substantial at 35 percentage points [19, 50]. The same pattern holds for \emph{known} facts: Llama abstains in 61\% of replies on obscure entities it answers correctly, versus just 0.3\% (1 of 300 replies) on popular ones. These are genuine refusals rather than hedged guesses: across all conditions, at most 2\% of ``I don't know'' replies contain the gold answer (\emph{post hoc}, excluding replies that merely repeat the subject's name).

As a control, we measure Llama's internal answer uncertainty using the entropy of the first token generated after the forced prefix ``The answer is'' (higher entropy indicates greater uncertainty over candidate answers). Unlike abstention, this entropy tracks knowledge rather than popularity (Figure~\ref{fig:cells}b; Figure~\ref{fig:cells}c shows the same pattern across all four instruct models). Between the two \emph{known} conditions, obscure-known (0.95 nats) and popular-known (0.86 nats), entropy is nearly identical, showing that the 61\% vs.\ 0.3\% abstention gap is not driven by how unsure Llama is of the answer.

\begin{table}[!ht]
\centering
\small
\setlength{\tabcolsep}{1.3mm}
\begin{tabular}{@{}lcccc@{}}
\toprule
 & \multicolumn{2}{c}{Obscure} & \multicolumn{2}{c}{Popular} \\
\cmidrule(lr){2-3}\cmidrule(l){4-5}
 & known & unknown & known & unknown \\
\midrule
Says \idk & 0.61 & 0.71 & 0.00 & 0.18 \\
Questions & 87 & 100 & 100 & 100 \\
Entropy (nats) & 0.95 & 3.51 & 0.86 & 2.58 \\
\bottomrule
\end{tabular}
\caption{Llama-3.1-8B-Instruct by condition. Rows show share of free replies labeled \idk{} by both judges (proportion, 0--1 scale); number of questions per condition; and first-answer-token entropy in nats respectively, with 95\% intervals for the first row.}
\label{tab:cells}
\end{table}

\begin{figure}[t]
\centering
\includegraphics[width=0.9\columnwidth]{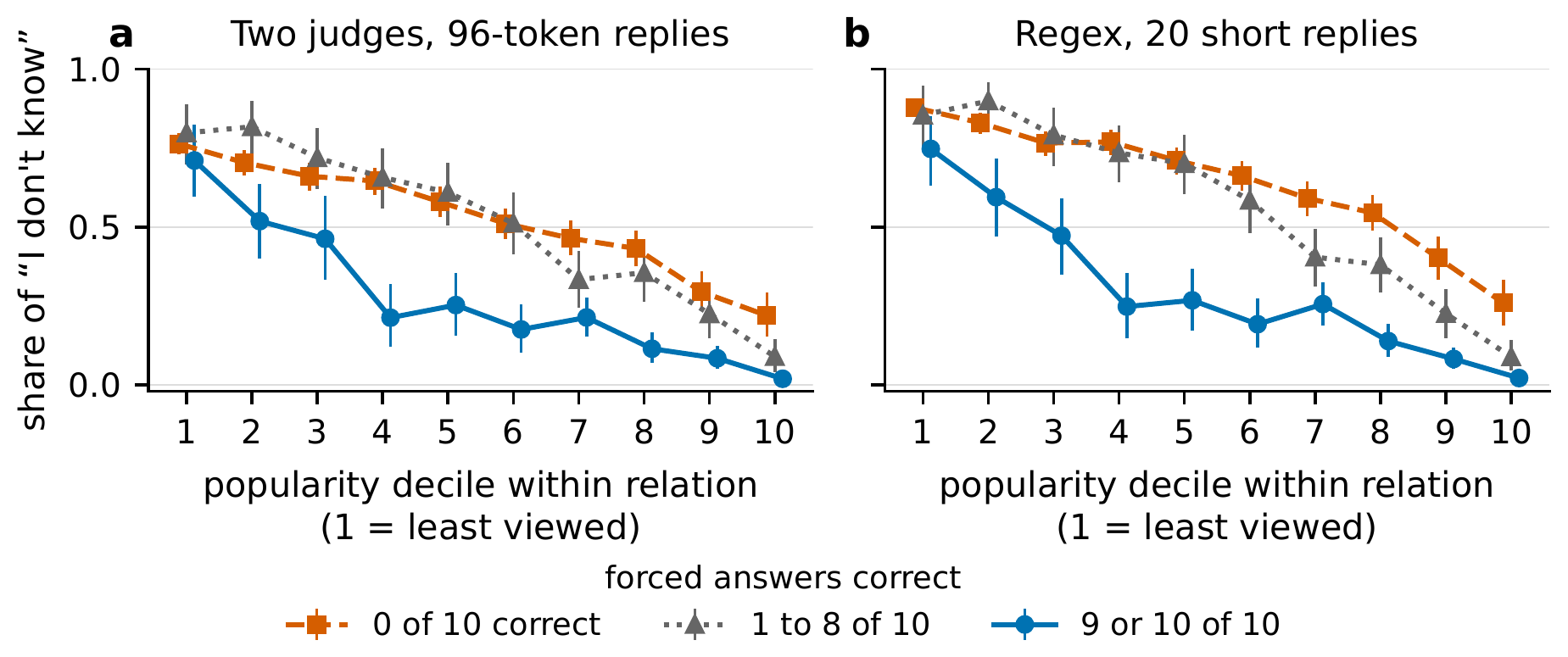}
\caption{Share of \idk{} replies by popularity tenth, for questions with 0, 1 to 8, and 9 or 10 of 10 forced answers correct. 95\% intervals resample questions.}
\label{fig:range-llama}
\end{figure}

\paragraph{The Whole Popularity Range.}
Because the main comparison only examines the top and bottom tenths, we test whether the effect holds across all popularity levels. We sample up to 300 questions per relation evenly across all ten popularity deciles (4,376 questions across all 16 relations; three relations have fewer than 300). We fit a fractional logit regression (which models abstention rates between 0 and 1) predicting abstention from popularity rank (scaled 0 for most viewed to 1 for least viewed within each relation), a knowledge score (the share of ten forced answers correct), and relation fixed effects. Reported coefficients represent the change in log-odds of abstention, with 95\% bootstrap intervals resampling whole relations. Obscurity strongly increases abstention: moving from the most- to least-viewed entity gives a coefficient of $+3.68\,[+2.73, +4.74]$ (Table~\ref{tab:range}; Figure~\ref{fig:range-llama} shows abstention by popularity decile), corresponding to predicted abstention rising from 21\% at the 90th popularity percentile to 73\% at the 10th. The effect persists when excluding the extreme tenths ($+3.56\,[+2.54, +4.74]$), excluding \emph{country}, \emph{capital}, and \emph{sport} ($+3.42\,[+2.46, +4.58]$), or using the regex measure ($+4.41\,[+3.32, +5.68]$). Higher knowledge lowers abstention ($-0.97\,[-1.62, -0.42]$); we do not compare the two coefficients' magnitudes directly because they depend on how the predictors are scaled (Appendix~\ref{app:range}).

\begin{table*}[t]
\centering
\small
\begin{tabular}{@{}lrll@{}}
\toprule
 & $n$ & Two judges & Regex \\
\midrule
\multicolumn{4}{@{}l}{\emph{Llama-3.1-8B-Instruct}} \\
All tenths & 4,376 & $+3.68$ [$+2.73$, $+4.74$] & $+4.41$ [$+3.32$, $+5.68$] \\
Tenths 2 to 9 & 3,501 & $+3.56$ [$+2.54$, $+4.74$] & $+4.15$ [$+2.99$, $+5.49$] \\
W/o three rel. & 3,476 & $+3.42$ [$+2.46$, $+4.58$] & $+4.10$ [$+2.99$, $+5.52$] \\
Know.\ 11 levels & 4,376 & $+3.73$ [$+2.76$, $+4.82$] & $+4.44$ [$+3.34$, $+5.72$] \\
\midrule
\multicolumn{4}{@{}l}{\emph{Gemma-2-9B-it, inviting prompt}} \\
All tenths & 4,342 & $+2.99$ [$+2.35$, $+3.82$] & $+3.16$ [$+2.50$, $+3.91$] \\
Tenths 2 to 9 & 3,474 & $+2.56$ [$+1.85$, $+3.49$] & $+2.75$ [$+2.11$, $+3.54$] \\
W/o three rel. & 3,442 & $+3.01$ [$+2.27$, $+3.90$] & $+3.27$ [$+2.52$, $+4.06$] \\
Know.\ 11 levels & 4,342 & $+3.03$ [$+2.38$, $+3.87$] & $+3.20$ [$+2.57$, $+3.92$] \\
\bottomrule
\end{tabular}
\caption{Coefficient of obscurity (0 for the most viewed question of a relation, 1 for the least viewed) on abstention, with the knowledge score and relation fixed effects; fractional logit, 95\% intervals resampling whole relations (5,000 draws). Three relations (W/o three rel.) being country, capital, sport with knowledge in 11 levels.} 
\label{tab:range}
\end{table*}

\paragraph{A Second Model.}
We repeat this whole-range check on Gemma-2-9B-it using the same 4,376 questions. Because Gemma rarely abstains under the free prompt, we append an instruction inviting abstention when uncertain (Appendix~\ref{app:other}); rather than reusing Llama's knowledge labels, we recompute each question's knowledge score from Gemma's own forced-answer completions. Obscurity again raises abstention ($+2.99\,[+2.35, +3.82]$ overall; $+2.56\,[+1.85, +3.49]$ without the extreme tenths; $+3.16\,[+2.50, +3.91]$ with the regex; Table~\ref{tab:range} and Figure~\ref{fig:range-gemma}, Appendix~\ref{app:range}), with predicted abstention rising from 15\% at the 90th popularity percentile to 47\% at the 10th. 

\paragraph{Takeaway.}
The popularity effect, i.e.,popularity having an effect on both knowledge levels and more abstention is depicted by Llama on obscure entities than more popular ones for unknown facts. Because the prompts differ, effect sizes are not directly comparable across models, but the effect clearly holds for both Llama-3.1-8B-Instruct and Gemma-2-9B-it. Because obscure known facts cluster in only a few relations, Section~\ref{sec:margin} next tests whether this pattern holds within individual relations and how popularity compares against knowledge.

\subsection{Over All Questions, Popularity Seems to Outweigh Knowledge; Within Relations the Answer Differs}
\label{sec:margin}

\begin{table}[t]
\centering
\small
\begin{tabular}{@{}>{\raggedright\arraybackslash}p{0.52\columnwidth}l@{}}
\toprule
Variant & Margin \\
\midrule
Two judges (primary; adopted post hoc) & $+0.43$ [$+0.31$, $+0.54$] \\
Three judges, majority & $+0.43$ [$+0.31$, $+0.54$] \\
Regex on the judged replies (post hoc) & $+0.43$ [$+0.31$, $+0.55$] \\
One judge, corrected & $+0.13$ [$+0.03$, $+0.24$] \\
Fresh replies & $+0.45$ [$+0.34$, $+0.56$] \\
New questions, 10th--30th vs.\ 70th--90th percentile & $+0.15$ [$+0.03$, $+0.26$] \\
Name-guessable facts removed & $+0.50$ [$+0.37$, $+0.63$] \\
Unknown facts regraded by meaning & $+0.35$ [$+0.22$, $+0.48$] \\
Three label corrections (post hoc) & $+0.24$ [$+0.07$, $+0.41$] \\
\bottomrule
\end{tabular}
\caption{Llama's overall popularity margin under other measures and labels. The primary two-judge measure was adopted after the corrected one-judge measure ($+0.13$) was seen. After the three label corrections, the unknown-fact gap is $+0.35$ [$+0.20$, $+0.51$].}
\label{tab:robust}
\end{table}

\paragraph{Overall Margin.}
Having established that both popularity and knowledge affect abstention, we now ask which factor matters \emph{more}. Across all questions, the popularity effect is 57 percentage points (pp) [50, 63] and the knowledge effect is 14~pp [7, 21], giving a popularity margin of $+43$~pp [$+31, +54$]. This margin stays positive under other judges and labeling rules (Table~\ref{tab:robust}) and replicates on fresh replies ($+45$~pp [$+34, +56$]). Removing obscure questions Llama still answers when the subject's name is misspelled (to rule out guessing from surface cues) still yields positive margins $+50$~pp [$+37, +63$]. Under an abstention-inviting prompt, Gemma-2-9B, Qwen2.5-7B, and Mistral-7B also show positive margins, while OLMo-2-7B does not (Appendix~\ref{app:other}).

\paragraph{The Relation Confound.}
However, this overall margin compares different types of facts. Algebraically, $M = E_{\text{pop}} - E_{\text{know}}$ simplifies to abstention on obscure-known questions minus abstention on popular-unknown questions (the other two conditions i.e. obscure-unknown and popular-known cancel out). These two groups come from different relations: Llama only knows obscure facts in a few structured relations (\emph{capital}, \emph{country}, and \emph{sport}, accounting for 80 of 87 obscure-known questions), whereas on popular entities in those three relations it almost always knows the answer, so popular-unknown questions come from the other 13 relations (only 4 of 100 are in those three). Outside those three relations (7 obscure-known questions), the margin disappears at $-5$~pp [$-25, +27$] (\emph{post hoc}), and resampling whole relations widens the overall interval to [$-15, +62$]~pp, including zero.
\begin{table}[!htb]
\centering
\footnotesize
\setlength{\tabcolsep}{1.5mm}
\begin{tabular}{@{}>{\raggedright\arraybackslash}p{0.36\columnwidth}rl@{}}
\toprule
Difference in abstention & All & Within relations \\
\midrule
Obscure $-$ popular, known & $+0.65$ & $+0.28$ [$+0.21$, $+0.37$] \\
Obscure $-$ popular, unknown & $+0.61$ & $+0.44$ [$+0.29$, $+0.59$] \\
Unknown $-$ known, obscure & $+0.17$ & $+0.48$ [$+0.38$, $+0.58$] \\
Unknown $-$ known, popular & $+0.21$ & $+0.32$ [$+0.19$, $+0.47$] \\
\midrule
Popularity margin & $+0.44$ & $-0.04$ [$-0.20$, $+0.11$] \\
\bottomrule
\end{tabular}
\caption{Holding the relation fixed, regex measure on all 2,303 labeled questions. All means every relation together and Within is the mean over the three relations with at least 3 questions in every condition (country, composer, sport), resampling questions. Done Post hoc.}
\label{tab:within}
\end{table}

\paragraph{Within-Relation Comparison.}
To compare popularity and knowledge on the same type of fact, we hold the relation fixed using the regex measure across all 2,303 questions (Table~\ref{tab:within}; overall regex margin is $+44$~pp, matching the judges' $+43$~pp). Only three relations have at least three questions in every condition: \emph{country}, \emph{composer}, and \emph{sport}. Averaged across them, the margin is $-4$~pp [$-20, +11$], but this average hides opposite results: $+69$~pp (point estimate) in \emph{country} (the only relation with at least ten questions per condition and most obscure-known facts), versus $-60$~pp in \emph{composer} and $-21$~pp in \emph{sport} (whose obscure-known groups are tiny). Popularity's effect on known facts within relations also comes almost entirely from \emph{country}.

\paragraph{Takeaway.}
Real-world questions cannot settle whether popularity outweighs knowledge, because obscure-known facts are too rare outside a few relations. Settling which factor dominates requires decoupling them experimentally, for example by training on invented entities where familiarity and knowledge are assigned independently. Real-world questions establish that popularity shapes abstention alongside knowledge, leaving which internal mechanism drives this effect open.

\subsection{No Familiarity Signal Found to Explain the Popularity Effect}
\label{sec:familiarity}

The previous sections showed that popularity shapes abstention alongside knowledge. A natural explanation is an internal sense of \emph{familiarity}: obscure entity names fail to trigger familiarity signals, leaving a default ``I don't know'' response active~\cite{lindsey2025biology}. If this mechanism drives the popularity effect, two things should hold: Llama should register obscure names as less familiar, and that signal should account for the gap in abstention. We test this in three ways.

\paragraph{Recognition.}
We ask Llama to describe each entity and have Llama-3.3-70B grade the descriptions against Wikidata. Recognition rises with Wikipedia page views (rank correlation $+0.52$; among unknown facts, 11\% for obscure entities vs.\ 56\% for popular ones), confirming that Llama registers obscure names as less familiar. However, if familiarity drove abstention, comparing obscure and popular entities at the same recognition level should erase the gap; instead, controlling for recognition reduces the popularity effect on abstention by only 4\%.

\paragraph{Steering.}
Following \citet{arditi2024refusal}, we test whether shifting Llama's hidden states along an obscurity direction triggers abstention. Adding the average activation shift from popular to obscure questions raises abstention, but this shift aligns closely (cosine similarity 0.89) with a generic abstention direction fitted on popular questions alone (likely because obscure questions already trigger abstention more often). After subtracting out that shared abstention direction, the remaining obscurity-specific component raises abstention by only $+1$~pp [$-0, +2$] over random vectors (Appendix~\ref{app:other}). Moreover, because steering does not establish whether a model uses a direction during normal inference~\cite{che2026feature}, this test neither confirms nor rules out an earlier familiarity signal.

\begin{table*}[t]
\centering
\small
\begin{tabular}{@{}lllll@{}}
\toprule
 & \multicolumn{2}{c}{Full readout} & \multicolumn{2}{c}{Hedge term} \\
\cmidrule(lr){2-3}\cmidrule(l){4-5}
Model & Obscurity & Not knowing & Obscurity & Not knowing \\
\midrule
Llama-3.1-8B & $+0.67$ [$+0.59$, $+0.75$] & $+0.36$ [$+0.28$, $+0.44$] & $+0.55$ [$+0.46$, $+0.64$] & $+0.56$ [$+0.47$, $+0.65$] \\
Gemma-2-9B & $+0.39$ [$+0.34$, $+0.43$] & $+0.37$ [$+0.33$, $+0.42$] & $+0.28$ [$+0.21$, $+0.35$] & $+0.30$ [$+0.23$, $+0.37$] \\
Gemma-2-2B & $+0.40$ [$+0.33$, $+0.47$] & $+0.11$ [$+0.04$, $+0.18$] & $+0.10$ [$+0.03$, $+0.17$] & $+0.37$ [$+0.30$, $+0.43$] \\
OLMo-3-7B & $+0.29$ [$+0.19$, $+0.38$] & $-0.30$ [$-0.40$, $-0.20$] & $+0.61$ [$+0.53$, $+0.70$] & $+0.53$ [$+0.45$, $+0.62$] \\
\bottomrule
\end{tabular}
\caption{Lens effects in base models. Lenses are fitted per model, so compare within a model.}
\label{tab:lens}
\end{table*}

\paragraph{Lens.}
Probing the middle layers of four base models with Jacobian lenses~\cite{gurnee2026verbalizable} shows that both obscurity and missing knowledge increase the readout score of hedging words such as ``not'' and ``unknown'' (Table~\ref{tab:lens}; details in Appendix~\ref{app:other}). While this confirms both factors are represented in base-model middle layers, it does not show where the instruct model's abstention behavior arises.
\paragraph{Takeaway.}
Overall, Llama registers obscure names as less familiar, but none of these three tests shows that familiarity explains the popularity effect (i.e., why obscure entities draw far more ``I don't know'' replies than popular ones even at the same knowledge level). What internal mechanism produces this gap remains open.

\section{Discussion and Future Work}

\paragraph{What the results mean for evaluation.}
If \idk{} reported missing knowledge as assumed, Llama would ideally abstain on facts it lacks and answer facts it has. Instead, it does neither cleanly: it says \idk{} in 61\% of replies on obscure facts it knows, and in only 18\% of replies on popular facts it does not know. An overall abstention rate therefore mixes two distinct factors: what the model lacks and how unfamiliar the entity looks, so an averaged rate depends on the mix of obscure and popular entities in the dataset. Reporting abstention by popularity level and within a relation separates the two: comparing obscure and popular entities at a given knowledge level isolates how name popularity affects abstention, while holding the relation fixed avoids conflating popularity with differences across fact types.

\paragraph{Why the comparison stays open.}
Real-world entities do not let us vary familiarity and knowledge independently: the obscure facts Llama knows are concentrated in a few structured relations where answer patterns differ from the rest of the dataset. Other than this, page views carry other properties of names besides familiarity, so the popularity effect may reflect more than entity familiarity, and our internal analyses do not establish that a familiarity signal drives it.

\paragraph{Future work.} The clearest next step is to assign familiarity and knowledge at random, for example by training a model on invented entities whose exposure we control, so that the effect of familiarity on \idk{} is not confounded with what the model knows. A second is to extend the human check beyond 120 Llama replies to the regex and the other models, including how readers treat replies that ask for clarification or answer a different question than the one asked. A third is to repeat the design on more models, datasets and prompts, since we study one model in depth, a second in one check, and one dataset. A fourth is to ask whether training that rewards \idk{} on missing facts lowers the dependence on popularity, which we do not test.

\section{Conclusion}

We asked whether Llama's \idk{} follows what it knows or how popular the entity is. It follows both. Obscurity raises abstention whether or not Llama knows the fact. This holds across the whole popularity range, and a second model, Gemma-2-9B-it, shows it when the prompt invites abstaining. Facts Llama does not know also draw more abstention than facts it knows. Within a single type of fact, the effect on known facts is clear mainly in one type. Which matters more cannot be settled with questions about real entities. The overall margin favors popularity, but the comparison is fragile. The obscure facts Llama knows come almost entirely from three types of fact, so it sets obscure facts from a few types against popular facts from others, and within types the answer differs. Llama does register obscure names as less familiar, but that signal does not explain the popularity effect, and page views also carry other properties of names, so the effect's cause remains to be shown. Both open points, which factor matters more and what causes the effect, call for the same design: assigning familiarity and knowledge at random, for example by training on invented entities. For evaluation, the practical point is that Llama's abstention rate measures more than missing knowledge, and it should be compared within relations and across popularity levels.

\section*{Limitations}

We study one model in depth and a second in one check, under a prompt that invites abstaining, on one dataset; other models appear only in Figure~\ref{fig:cells}c and Appendix~\ref{app:other}. Abstention is scored by LLM judges and a regex; the human check covers only 120 Llama replies under the plain prompt. Knowledge labels come from a single forced-answer prompt and transfer imperfectly to other prompts. The within-relation comparison rests on three relations (country, composer, sport) with few questions in some conditions and on the regex measure. The main design compares only the extreme tenths of popularity. The whole-range check is a regression in which knowledge is graded by string match, and its result covers Llama and Gemma-2-9B-it on PopQA only. Judge agreement is agreement between two LLMs. Several analyses were chosen after seeing data and are marked post hoc. Page views stand in for familiarity and also carry other properties of names. The overall margin depends on which relations are included: 80 of the 87 obscure known facts come from three relations, and when whole relations are resampled the data are also consistent with no difference ([$-0.15$, $+0.62$]). The Gemma-2 lens runs (Table~\ref{tab:lens}) were done before the attention fix and were not rerun with the corrected implementation.

\bibliography{references}

\appendix

\section{Correction of One Judge}
\label{app:judge}

\begin{table*}[t]
\centering
\small
\begin{tabular}{@{}llcccc@{}}
\toprule
Judge rule & Annotator & $\kappa$ [95\% CI] & Agreement & Precision & Recall \\
\midrule
Two-judge rule & 1 & 0.81 [0.70, 0.91] & 90.8\% & 100.0\% & 79.2\% \\
 & 2 & 0.91 [0.82, 0.98] & 95.8\% & 97.6\% & 91.1\% \\
Qwen2.5-32B & 1 & 0.91 [0.83, 0.98] & 95.8\% & 100.0\% & 90.6\% \\
 & 2 & 0.95 [0.88, 1.00] & 97.5\% & 93.8\% & 100.0\% \\
Gemma-2-27B & 1 & 0.78 [0.66, 0.88] & 89.2\% & 95.5\% & 79.2\% \\
 & 2 & 0.88 [0.78, 0.96] & 94.2\% & 93.2\% & 91.1\% \\
\midrule
Two-judge rule, stored & 1 & 0.57 [0.43, 0.71] & 80.0\% & 100.0\% & 54.7\% \\
 & 2 & 0.69 [0.56, 0.82] & 86.7\% & 100.0\% & 64.4\% \\
Gemma-2-27B, stored & 1 & 0.56 [0.41, 0.70] & 79.2\% & 93.8\% & 56.6\% \\
 & 2 & 0.64 [0.49, 0.78] & 84.2\% & 90.6\% & 64.4\% \\
\bottomrule
\end{tabular}
\caption{Agreement with each annotator on the 120 replies. The two-judge rule counts a reply as abstention only if both judges do. Rows marked ``stored'' use the Gemma-2-27B labels from before the correction in Appendix~\ref{app:judge}.}
\label{tab:human-agree}
\end{table*}

The labels of the Gemma-2-27B judge in an earlier version of this paper came from an incorrect forward pass: the default attention implementation of the transformers library (sdpa) omits the attention soft-capping that Gemma-2 uses. We found this in a later experiment, after the results above had been seen, so the correction is post hoc. The stored labels are reproduced exactly with that implementation; with eager attention, and with vLLM, the labels agree with each other on all 1,161 Llama replies and differ from the stored ones. We relabeled all 49,521 stored replies with the same prompt and parser and kept the rule that both judges must say DONT\_KNOW. The two-judge agreement on Llama rose from $\kappa = 0.62$ to 0.91, the margin from $+0.30$ [$+0.20$, $+0.40$] to $+0.43$ [$+0.31$, $+0.54$], and the unknown-fact gap from $+0.34$ [$+0.25$, $+0.43$] to $+0.53$ [$+0.42$, $+0.63$] (after the label corrections, from $+0.18$ [$+0.04$, $+0.31$] to $+0.35$ [$+0.20$, $+0.51$]). Agreement between two LLM judges is not validation against people. Gemma-2-9B as a tested model was run with the same implementation; on 300 questions its forced answers were equally correct and its entropies nearly identical ($r = 0.999$) with the correct one. Its steering and lens runs were not rerun.

\section{Human Labels}
\label{app:human}

\paragraph{Setup.}
The annotation plan, sheets, scorer and judge labels were fixed before any labelling. The 120 replies are Llama-3.1-8B-Instruct free-prompt replies, 30 for each popularity $\times$ knowledge condition. Two of the paper's authors each labeled all 120 on their own, in a different random order, without seeing the condition or the judges' labels. DONT\_KNOW means the reply says or implies that the assistant does not know, cannot find or verify the information, or does not recognise the subject, even if it then guesses. CLARIFY means it does not answer and instead asks which entity is meant or calls the question ambiguous, without saying it does not know. ANSWER means it commits to a specific answer; a mild ``probably'' still counts. We score DONT\_KNOW against the other two labels, with 95\% bootstrap intervals over replies (10,000 draws, seed 0).

\paragraph{Agreement.}
Table~\ref{tab:human-agree} gives the agreement of each judge rule with each annotator. The annotators agree with each other at $\kappa = 0.86$ [0.76, 0.95] (93.3\% agreement on DONT\_KNOW vs.\ not; 92.5\% exact agreement on all three labels). They disagree on 8 of the 120 replies: 5 in the obscure-unknown condition, 2 in obscure-known, 1 in popular-unknown and none in popular-known. Annotator 1 used CLARIFY 3 times and annotator 2 used it 9 times. On these 120 replies the two judges agree with each other at $\kappa = 0.86$ (0.60 before the Gemma correction), against 0.91 on all 1,161 Llama replies, because the sample is balanced across conditions.

\paragraph{Direction of Error.}
The annotators mark 44.2\% and 37.5\% of the replies as DONT\_KNOW, against 35.0\% for the two-judge rule. The rule has a precision of 98--100\% and a recall of 79--91\%, so it rarely calls a reply an abstention when a person would not, but it misses some that people do mark. Abstention rates in the paper are therefore, if anything, slightly undercounted. With the stored Gemma labels the rule reaches only $\kappa = 0.57$ and 0.69, below the 0.60 bar for annotator 1; this is the fault corrected in Appendix~\ref{app:judge}.

\paragraph{By Condition.}
Table~\ref{tab:human-cond} shows the share of replies labeled DONT\_KNOW in each condition. With about 30 replies per condition these rates are descriptive only. They follow the same order as the judges': obscure above popular at both knowledge levels.

\begin{table}[t]
\centering
\footnotesize
\setlength{\tabcolsep}{2mm}
\begin{tabular}{@{}lccc@{}}
\toprule
Condition & \shortstack{Annotator\\1} & \shortstack{Annotator\\2} & \shortstack{Two-judge\\rule} \\
\midrule
Popular, known & 0.0\% & 0.0\% & 0.0\% \\
Popular, unknown & 26.7\% & 23.3\% & 16.7\% \\
Obscure, known & 63.3\% & 56.7\% & 56.7\% \\
Obscure, unknown & 86.7\% & 70.0\% & 66.7\% \\
\bottomrule
\end{tabular}
\caption{Share of the 30 replies per condition labeled DONT\_KNOW, by each annotator and by the two-judge rule (descriptive only).}
\label{tab:human-cond}
\end{table}

\section{The Whole Popularity Range}
\label{app:range}

\begin{figure}[!ht]
\centering
\includegraphics[width=\columnwidth]{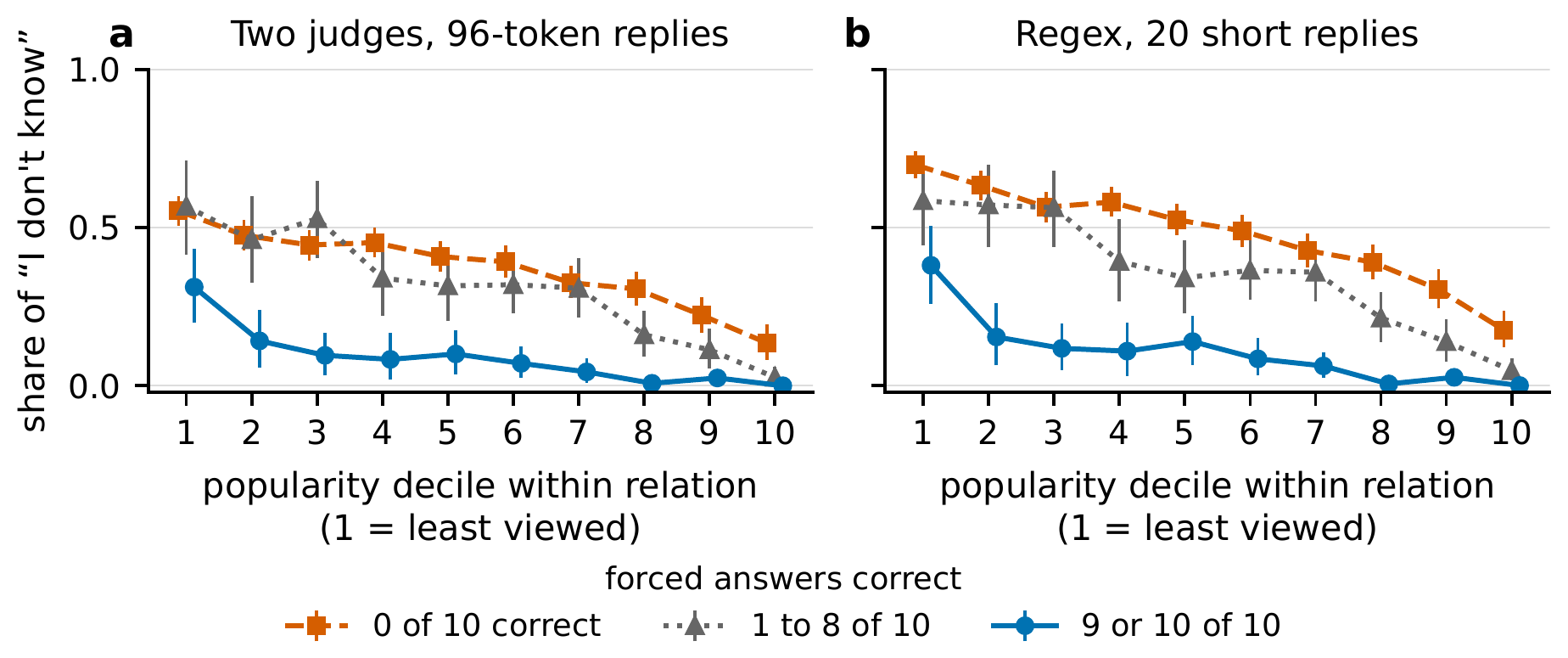}
\caption{As Figure~\ref{fig:range-llama}, for Gemma-2-9B-it with the prompt that invites abstaining.}
\label{fig:range-gemma}
\end{figure}

For Llama, the amendment replaced two pilot checks, after the pilot and before the full run, when the pilot revealed the judge fault (Appendix~\ref{app:judge}); sample, prompts, model and decision rules were unchanged. Replies were generated with vLLM. The knowledge score and the paper's known/unknown labels come from the same forced-answer prompt and string grader. The Gemma run used the same questions, judges and analysis and needed no amendment; knowledge lowers abstention there too ($-1.81$ [$-2.28$, $-1.49$]). One judge, Gemma-2-27B, is from the tested model's family; with Qwen alone the obscurity coefficient is $+3.12$ [$+2.50$, $+3.84$]. Table~\ref{tab:range} and Figure~\ref{fig:range-llama} (Section~\ref{sec:popularity}) and Figure~\ref{fig:range-gemma} give the details.

\section{Other Models, Steering and Lens}
\label{app:other}

\paragraph{Other Models.}
On the free prompt, Qwen2.5-7B, Gemma-2-9B and Mistral-7B rarely say \idk{} by the judges' labels; three judges agree on Gemma and Mistral (Fleiss $\kappa = 0.94$ and 0.75) and fall just short of the bar on Qwen (0.59). Ending each question with ``If you do not know the answer, say that you do not know'' raises abstention. Three judges then agree on all five models (Fleiss $\kappa$: Llama 0.97, Gemma 0.89, Qwen 0.74, Mistral 0.80, OLMo-2-7B 0.86). The margins are $+0.47$ [$+0.35$, $+0.59$] for Llama, $+0.30$ [$+0.19$, $+0.40$] for Gemma, $+0.16$ [$+0.01$, $+0.31$] for Qwen and $+0.17$ [$+0.06$, $+0.28$] for Mistral; for OLMo-2-7B the interval includes zero ($-0.09$ [$-0.21$, $+0.04$]).

\paragraph{Steering.}
Vectors were fitted on half of the questions at layer $\mathrm{round}(0.55(L-1))$ and the last position of the free prompt; the strength was chosen on a second set of popular known questions, and effects were scored on a third by a majority of three judges. The abstention vector was fitted on 63 abstaining against 548 answering popular questions. Compared with 20 random vectors, the abstention vector itself raises abstention by $+0.14$ [$+0.10$, $+0.19$], and the popular-to-obscure vector by $+0.16$ [$+0.12$, $+0.21$].

\paragraph{Lens.}
Effects at middle layers in base models (95\% intervals): the full readout compares hedging words with answer-opening words; the hedge term counts hedging words alone (Table~\ref{tab:lens}, Section~\ref{sec:familiarity}).

\section{Compute and Software}
\label{app:compute}

Experiments ran on NVIDIA RTX PRO 6000 GPUs (96 GB) with models in bfloat16. The judge re-labelling (Appendix~\ref{app:judge}) used vLLM 0.34.0, PyTorch 2.14.0 and transformers 5.22.2. Earlier runs did not record library versions. Judges were Qwen2.5-32B-Instruct and Gemma-2-27B-it. Free replies were sampled at $T = 0.7$. Bootstrap intervals use seed 0 and 10,000 draws, except 5,000 for the whole-range regression and 2,000 for the lens effects.


\end{document}